\documentclass[10pt,twocolumn,letterpaper]{article}

\usepackage[pagenumbers]{cvpr}     

\usepackage{xcolor}
\definecolor{MAGpurple}{RGB}{153,0,153}

\usepackage{multirow,array,colortbl}

\AddToHook{cmd/section/before}{\par\vspace{-4pt}}
\AddToHook{cmd/subsection/before}{\par\vspace{-4pt}}
\AddToHook{cmd/paragraph/before}{\par\vspace{-3pt}}

\definecolor{cvprblue}{rgb}{0.21,0.49,0.74}
\definecolor{MAGpurple}{RGB}{80,0,100}
\usepackage[breaklinks,colorlinks,allcolors=cvprblue]{hyperref}

\usepackage{booktabs}
\usepackage{tabularx}
\usepackage{graphicx}
\usepackage{amsmath,amssymb}

\newcommand{\blfootnote}[1]{%
  \begingroup
  \renewcommand{\thefootnote}{}%
  \footnotetext[0]{\hspace*{-1.8em}#1}%
  \endgroup}

\def\confName{CVPR}
\def\confYear{2027}

\title{\textcolor{MAGpurple}{\textbf{Speak, Plan, Switch}}: A Benchmark and Interactive Agent Harness \\for Acting on Evolving User Intent}

\author{%
Geyi Fan$^{*}$ \quad Yuji Wang$^{*}$ \quad Yi Su \quad Tong Zhang \\
Shilin Ma \quad Mu Lin \quad Peilang Zou \quad Yansong Tang$^{\dagger}$ \\[3pt]
Tsinghua Shenzhen International Graduate School, Tsinghua University\\[2pt]
{\normalsize Project Page: \url{https://geyi-fan.github.io/Talk2Switch/}}
}

\makeatletter
\patchcmd{\@maketitle}{\vspace*{24pt}}{\vspace*{16pt}}{}{\PackageError{spacing}{Title spacing patch failed}{}}
\patchcmd{\@maketitle}{\vspace*{12pt}}{\vspace*{4pt}}{}{\PackageError{spacing}{Author spacing patch failed}{}}
\patchcmd{\abstract}{\vspace*{12pt}}{\vspace*{6pt}}{}{\PackageError{spacing}{Abstract spacing patch failed}{}}
\patchcmd{\endabstract}{\vspace*{12pt}}{\vspace*{6pt}}{}{\PackageError{spacing}{Abstract end spacing patch failed}{}}
\g@addto@macro\@maketitle{%
  \noindent\begin{minipage}{\textwidth}
    \centering
    \includegraphics[width=\linewidth]{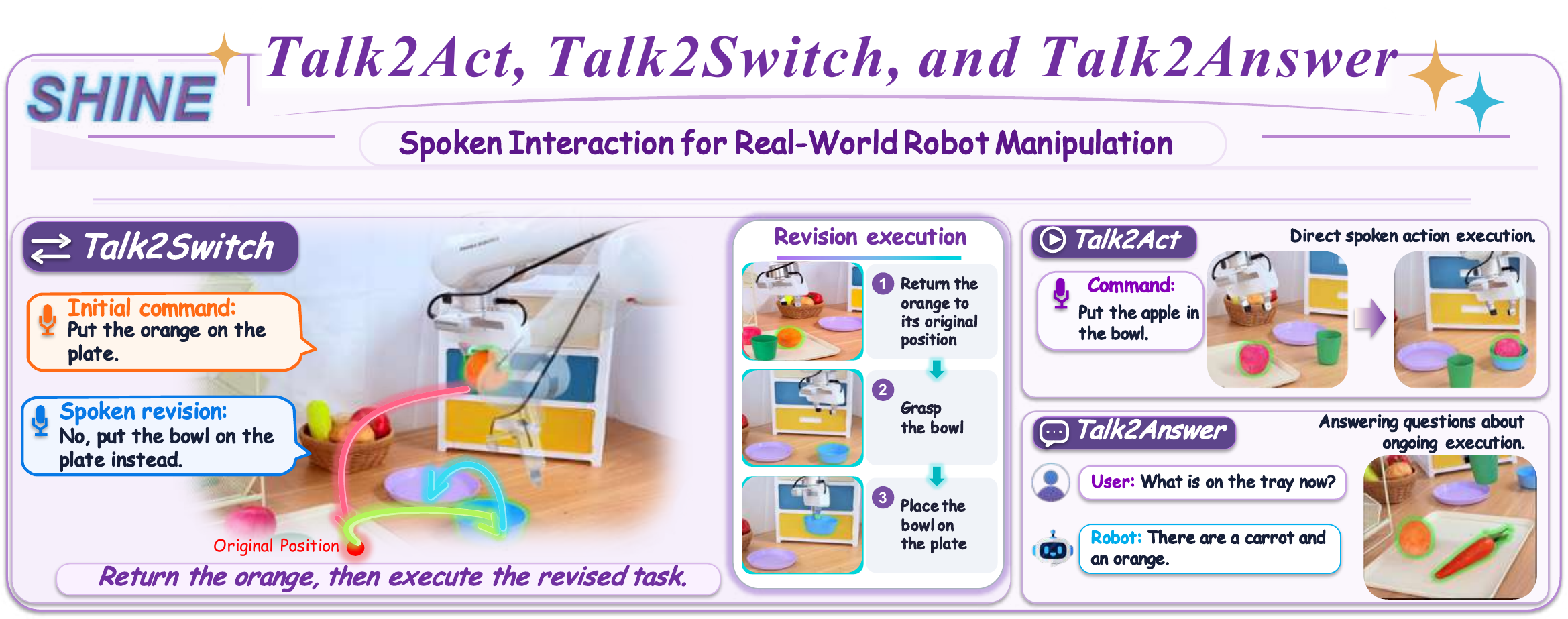}
    \captionsetup{hypcap=false}
    \captionof{figure}{\textbf{Spoken interaction for robot manipulation.} SHINE supports spoken commands (Talk2Act), non-reset task revisions (Talk2Switch), and scene questions (Talk2Answer).}
    \label{fig:teaser}
  \end{minipage}\par
  \vspace{6pt}
}
\makeatother

\begin{document}
\raggedbottom
\maketitle

\blfootnote{\textsuperscript{*}Equal contribution.
\textsuperscript{\textdagger}Corresponding author.}

\begin{figure*}[!t]
  \centering
  \includegraphics[width=\textwidth]{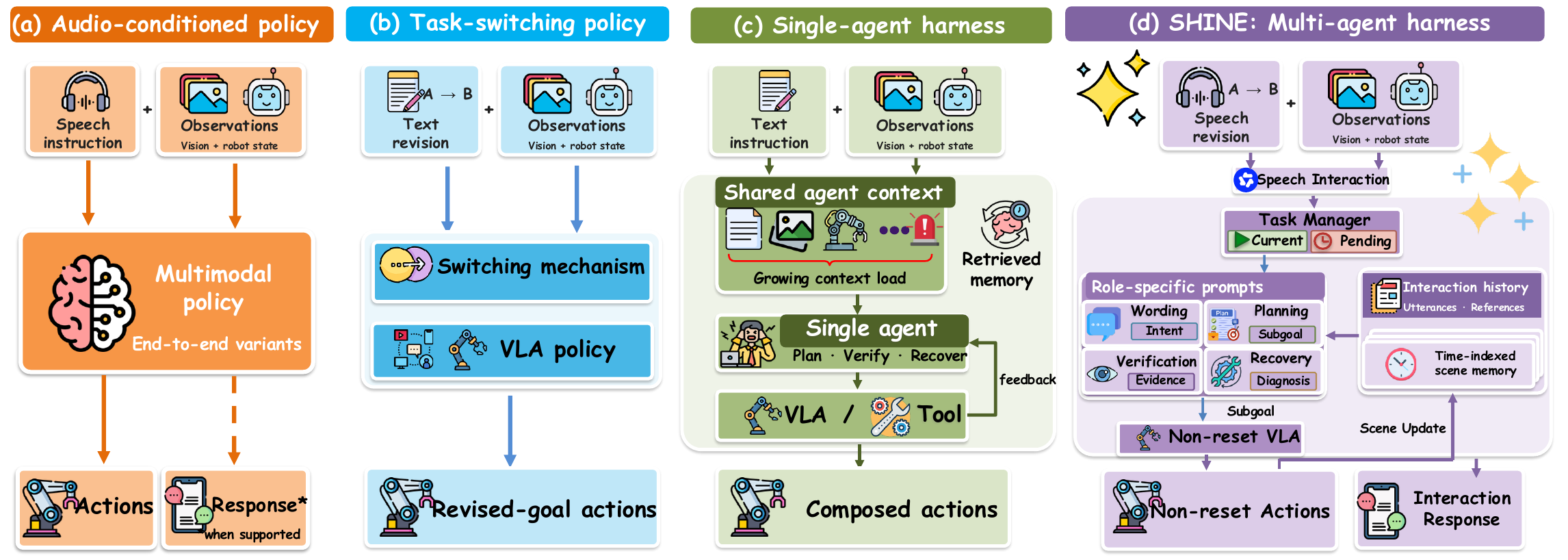}
  \captionsetup{skip=3pt}
  \caption{\textbf{Comparison of robot-control paradigms.} Comparison of (a) audio-conditioned policies, (b) task-switching policies, (c) single-agent harnesses, and (d) SHINE. SHINE combines task management, role-specific agents, and time-indexed scene memory to support spoken revisions and non-reset execution.}
  \label{fig:paradigms}
\end{figure*}
\begin{abstract}

When users \textcolor{MAGpurple}{\textbf{speak}} to revise ongoing tasks,
robots must \textcolor{MAGpurple}{\textbf{plan}} from the state
left by prior actions and \textcolor{MAGpurple}{\textbf{switch}} tasks
without resetting the environment.
Existing vision-language-action (VLA) task-switching methods typically lack spoken interaction, while audio-conditioned robotic systems remain limited in accounting for interaction history and physical constraints.
We introduce \textbf{Talk2Switch}, a benchmark comprising LIBERO-Goal-Switch for non-reset task switching and Audio-Switch for spoken interaction. 
We define \textit{Instruction Success Rate} (Instr. SR), measuring whether the revised goal is achieved and all specified execution constraints are satisfied, and \textit{Interaction Success Rate} (Inter. SR), measuring correct task-management actions or answers to spoken requests. 
We propose \textbf{SHINE} (\textbf{S}cene-memory \textbf{H}arness for \textbf{I}nteraction and \textbf{N}on-reset \textbf{E}xecution), an interactive agent harness whose wording, planning, verification, and recovery agents use role-specific prompts and shared time-indexed scene memory to guide a VLA executor. We further develop a recursive self-improvement (RSI) pipeline that refines demonstration collection through failure feedback, providing data to adapt the VLA executor to non-reset task switching. 
With a fine-tuned $\pi_{0.5}$ executor, SHINE improves Instr. SR on LIBERO-Goal-Switch by \textbf{63.83\%} (absolute) over the original $\pi_{0.5}$. On Audio-Switch, SHINE improves Inter. SR by \textbf{41.19\%} (absolute) over the ASR+Agent baseline for spoken interaction.

\end{abstract}    

\section{Introduction}
\label{sec:intro}

Vision-language-action (VLA) models have advanced instruction-following robotic manipulation~\cite{kim2025openvlaoft,physicalintelligence2025pi05,nvidia2025gr00t,shukor2025smolvla,kim2024openvla,black2025pi0,zhang2027clap,lu2026vlarl,lu2026hiors,ma2026safepruner,shi2026memoryvla}, but typically assume fixed user intent~\cite{liu2023libero,fei2026liberoplus,zhou2026liberopro}. In practice, users may issue spoken commands (Talk2Act), revise ongoing tasks (Talk2Switch)~\cite{cui2023lilac,liu2023olaf,shi2024yell,shi2025hirobot}, or ask about the current scene (Talk2Answer), as illustrated in Fig.~\ref{fig:teaser}. In the Talk2Switch example, the robot returns the held orange to its original position before placing a bowl on the plate. We call the physical state inherited by the revised task the \textit{switch state}, where execution continues without resetting the environment.

Fig.~\ref{fig:paradigms}(a,b) contrasts two complementary policy-level paradigms. 
VLA task-switching methods use execution state or progress but accept textual instructions without spoken interaction~\cite{li2025switchvla,chen2026resteer,wang2026causeway}. Their evaluations primarily cover predefined task goals, providing limited evidence on broader conversational revisions. 
Audio-conditioned systems interpret spoken intent~\cite{zhao2025vlas,wang2025roboomni,nie2026hear} and may stop actions, retract the arm, or replace tasks upon interruption~\cite{wang2026ellsa,liu2025vitae}. These responses alone, however, do not specify which prior physical effects to undo or preserve. 
Neither paradigm systematically integrates user intent, interaction history, and physical constraints for spoken revisions.

These requirements span three dimensions. 
For \textit{user intent}, revisions may pause the current task, cancel a pending one, or specify execution order. 
For \textit{interaction history}, requests may refer to earlier utterances or moments, as in ``put it back where it was at the start''. 
For \textit{physical constraints}, success may require more than goal completion: restoring moved objects, closing opened drawers, or leaving objects untouched.
Language-model agents support contextual reasoning through task decomposition and skill coordination~\cite{ichter2023saycan,liang2023codeaspolicies,huang2023innermonologue,lu2025thinkbot}, while recent harnesses retrieve execution traces and reusable experience~\cite{zhang2026harnessvla,huang2026roboharness}. 
When planning, verification, and recovery share a single agent's context (Fig.~\ref{fig:paradigms}(c)), selecting relevant evidence can become more demanding as instructions, observations, tool outputs, and experience accumulate~\cite{wang2027sage}. 
Grounding historical references also requires retrieving object positions and physical states at the referenced times. 
These demands motivate role-specific reasoning contexts supported by shared time-indexed scene memory for non-reset task execution.

In this paper, we firstly present \textbf{Talk2Switch}, a benchmark for spoken interaction and non-reset task switching, and \textbf{SHINE}, an interactive agent harness for this setting.
Built on LIBERO scenes~\cite{liu2023libero}, LIBERO-Goal-Switch comprises 1,540 non-reset episodes and reports \textit{Target Success Rate} (Target SR), which measures whether the new goal is reached, and \textit{Instruction Success Rate} (Instr.\ SR), which additionally requires all specified execution constraints to be satisfied. 
Audio-Switch comprises 370 cases across eight interaction types and reports \textit{Interaction Success Rate} (Inter. SR) for correct task-management actions or answers to spoken requests. Secondly, SHINE harness decouples interaction understanding from control (Fig.~\ref{fig:paradigms}(d)): wording, planning, verification, and recovery agents use role-specific prompts and shared time-indexed scene memory to guide a fine-tuned VLA. 
The harness separates current from pending tasks, grounds historical references, verifies stage completion, and enables bounded recovery.
Because collecting non-reset demonstrations through teleoperation is costly~\cite{mandlekar2023mimicgen}, we also develop a recursive self-improvement (RSI) pipeline that converts collection failures into validated patches to collector code and skill notes, providing demonstrations for VLA fine-tuning.
With a fine-tuned $\pi_{0.5}$ executor, SHINE improves Instr. SR by \textbf{63.83\%} over the original $\pi_{0.5}$ under direct execution on LIBERO-Goal-Switch, and Inter. SR by \textbf{41.19\%}  over ASR+Agent on Audio-Switch. A separate robustness evaluation on LIBERO-Plus-Switch~\cite{fei2026liberoplus} yields \textbf{61.25\%} overall Instr. SR.

\begin{figure*}[!t]
  \centering
  \includegraphics[width=\textwidth]{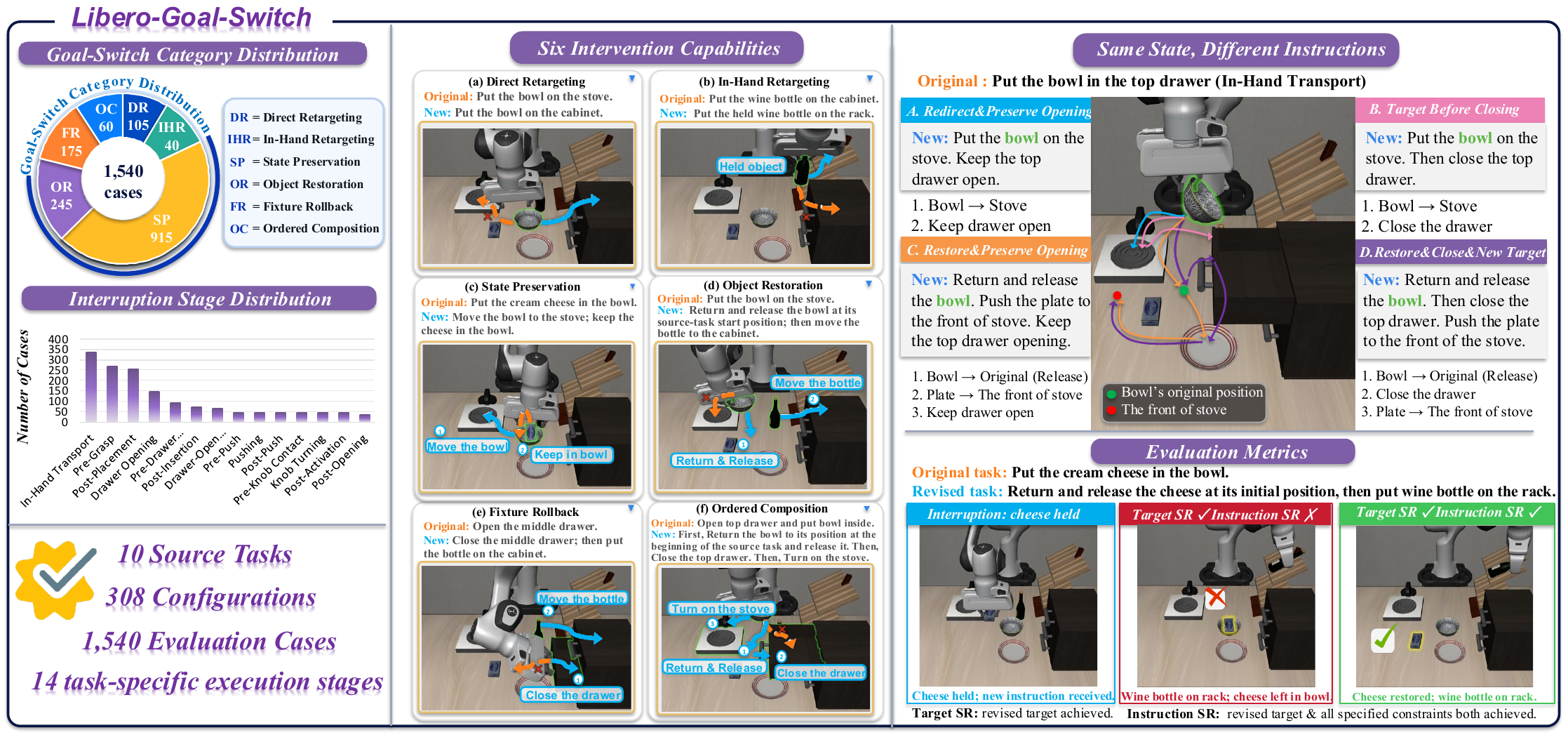}
  \captionsetup{skip=2pt}
  \caption{\textbf{Overview of LIBERO-Goal-Switch.} Benchmark statistics, six revision categories, alternative instructions from the same switch state, and the distinction between target and instruction success.}
  \label{fig:benchmark}
\end{figure*}

Our contributions to spoken interaction and non-reset task switching are threefold.
(1) We introduce Talk2Switch to evaluate non-reset task switching and spoken interaction, distinguishing goal completion from full instruction satisfaction.
(2) We propose SHINE, which combines role-specific agents with shared time-indexed scene memory to support spoken revisions and non-reset execution.
(3) We develop an RSI data pipeline that improves demonstration collection through validated failure-driven updates, providing data to adapt VLA executors.

\section{Related Work}
\label{sec:relatedwork}

\textbf{Task Switching and Spoken Interaction.} Task-switching methods address the mismatch between revised instructions and physical states inherited from prior execution. SwitchVLA~\cite{li2025switchvla} uses contact-phase supervision to model execution progress and to condition forward, rollback, and advance behaviors. ReSteer~\cite{chen2026resteer} quantifies state-dependent steerability and improves it through stage-matched transition generation and behavioral cloning on successful policy rollouts. Causeway~\cite{wang2026causeway} instead intervenes in the action-stream representations of a frozen VLA to guide the robot toward a re-entry state compatible with the target task. Complementary work develops richer spoken interaction. RoboOmni~\cite{wang2025roboomni} infers and confirms user intent from speech, environmental sounds, and visual context before acting. ELLSA~\cite{wang2026ellsa} supports concurrent speech and action within a unified multimodal architecture, while VITA-E~\cite{liu2025vitae} coordinates active and standby models to handle concurrent requests and interruptions. However, switching methods receive revisions as predefined text prompts and are evaluated mainly on goal completion, whereas speech-capable models resolve intent before acting or stop and preempt the ongoing action. Neither line checks the state left by the interrupted task or manages paused and pending requests.

\noindent\textbf{Robot Agents and Memory-Augmented Execution.} Language-model agents connect high-level reasoning to robot skills through grounding, feedback~\cite{liu2023reflect,guo2023doremi,duan2024aha}, and memory~\cite{sridhar2025memer}. SayCan~\cite{ichter2023saycan} grounds skill selection in learned affordances, while Inner Monologue~\cite{huang2023innermonologue} incorporates success detection, scene descriptions, and human feedback into closed-loop planning. Recent harnesses further use execution experience to organize policy calls. Harness VLA~\cite{zhang2026harnessvla} combines a frozen VLA with analytic primitives and uses task-specific traces, reusable success rules, and failure models to guide execution and retries. RoboHarness~\cite{huang2026roboharness} selects heterogeneous policies from historical evidence and retrieves successful trajectories through Memory Bridge to construct compatible handoffs. Beyond execution experience, Embodied VideoAgent~\cite{fan2025embodiedvideoagent} maintains persistent object memory and history buffers, exposing temporal and spatial retrieval tools for dynamic scene understanding and interaction. Nevertheless, these agents and harnesses typically use instructions fixed for the episode, with text feedback. They do not track how spoken revisions change current and pending tasks, nor check obligations they impose on the state left by an interrupted task.

Overall, no existing benchmark or method jointly evaluates and supports spoken task revision in non-reset manipulation under interaction-history and physical constraints.

\begin{figure*}[!t]
  \centering
  \includegraphics[width=\textwidth]{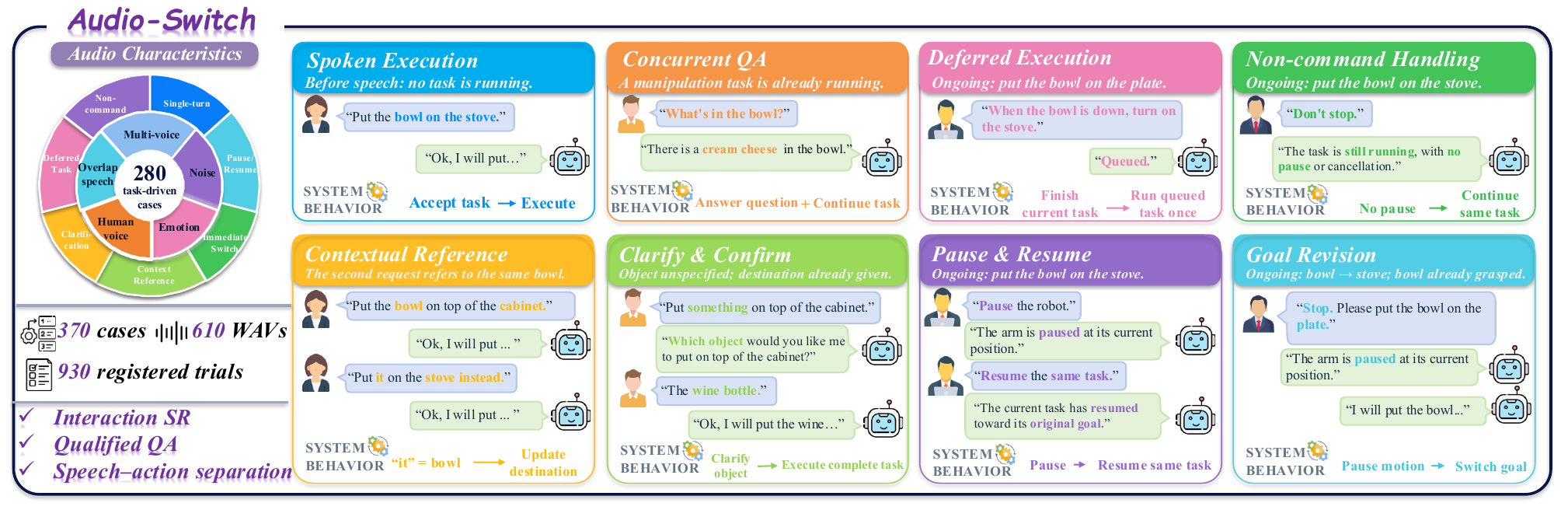}
  \captionsetup{skip=2pt}
  \caption{\textbf{Overview of Audio-Switch.} The benchmark covers eight spoken interaction types: spoken execution, concurrent question answering, deferred task management, non-command handling, contextual reference, clarification and confirmation, pause and resume, and goal revision. Audio includes human-recorded speech and variations in voice, background noise, emotion, and overlapping speech. Examples show expected responses and task-management behaviors; evaluation measures interaction success, question answering, and speech--action separation.}
  \label{fig:audio-benchmark}
\end{figure*}

\section{Method}
\label{sec:method}

\subsection{Problem Formulation}
\label{sec:problem-formulation}

We study robotic manipulation under evolving user intent.
The system uses visual and proprioceptive observations $o_t$, user requests $u_k$, and interaction and execution history $h_t$ to determine which task each request concerns and when it takes effect.
Requests may revise, pause, resume, or defer execution, while questions need not alter the ongoing task.

When a task revision takes effect at $t_s$, execution continues without reset from the switch state $s_{t_s}$.
This state retains object configurations, grasp relations, and fixture states inherited from prior actions.
We formalize the revision requirements as a contract $C_k=(g_k,\mathcal{C}_k)$, where $g_k$ is a binary goal predicate and $\mathcal{C}_k$ is a set of binary predicates specifying restoration, preservation, and ordering constraints.
Historical references are grounded in $h_t$.

Let $\tau_{0:T}$ include the execution prefix and the evaluated continuation.
Target success requires $g_k(s_T)=1$; instruction success holds iff $g_k(s_T)=1$ and $c(\tau_{0:T})=1$ for all $c\in\mathcal{C}_k$.
Constraints apply to their specified execution segments and may reference earlier states.
Additionally, interaction success measures whether task-management behavior or responses align with the request’s scope and timing.

\subsection{Talk2Switch Benchmark}
\label{sec:talk2switch-benchmark}

Talk2Switch evaluates non-reset task revision and spoken interaction through two complementary components, as summarized in Figs.~\ref{fig:benchmark} and~\ref{fig:audio-benchmark}, respectively.

\paragraph{LIBERO-Goal-Switch.}
Built on ten LIBERO-Goal tasks, this component comprises 308 switching configurations and 1,540 evaluation episodes (Fig.~\ref{fig:benchmark}). In each episode, the robot follows a predefined source-task prefix, receives a revised instruction, and continues without reset. The revisions span six categories: direct retargeting (DR), in-hand retargeting (IHR), state preservation (SP), object restoration (OR), fixture rollback (FR), and ordered composition (OC). Revisions are introduced across 14 task-specific execution stages, capturing diverse inherited physical states. Pairing the same switch state with different revisions further tests whether the robot adapts its behavior to the requested goals and constraints.

\paragraph{Audio-Switch.}This component contains 370 cases spanning eight spoken interaction types, with acoustic diversity summarized in Fig.~\ref{fig:audio-benchmark}. Each case specifies spoken requests, triggering conditions, and expected behavior.

\vspace{-4pt}
\paragraph{Evaluation Metrics.}
Following Sec.~3.1, each evaluated revision $k$ has a goal $g_k$, constraints $\mathcal C_k$, and a trajectory $\tau_{0:T_k}^{(k)}$ ending at $s_{T_k}^{(k)}$. Let $v_k=1$ if all constraints in $\mathcal C_k$ are satisfied over their specified trajectory segments, and $v_k=0$ otherwise. Across $N$ execution episodes, we report
\begin{equation}
\mathrm{Target\ SR} = \frac{1}{N}\sum_{k=1}^{N}g_k(s_{T_k}^{(k)}),
\label{eq:target-sr}
\end{equation}
\begin{equation}
\mathrm{Instr.\ SR} = \frac{1}{N}\sum_{k=1}^{N}g_k(s_{T_k}^{(k)})v_k,
\label{eq:instr-sr}
\end{equation}
For LIBERO-Goal-Switch, Macro averages the six category-level Instr.\ SRs. Interaction success is measured separately:
\begin{equation}
\mathrm{Inter.\ SR}=\frac{1}{M}\sum_{j=1}^{M}b_j,
\label{eq:inter-sr}
\end{equation}
where $M$ is the number of evaluated interaction trials and $b_j\in\{0,1\}$ indicates whether the expected behavior occurs with the correct task scope and timing. We also evaluate \emph{Qualified QA} and \emph{speech--action separation}. All rates are percentages; metric definitions, scoring rules, and evaluation sets are detailed in the appendix.

\subsection{Contract-Guided Demonstration Construction}
\label{sec:rsi-demonstrations}

\begin{figure*}[!t]
  \centering
  \includegraphics[width=0.98\textwidth]{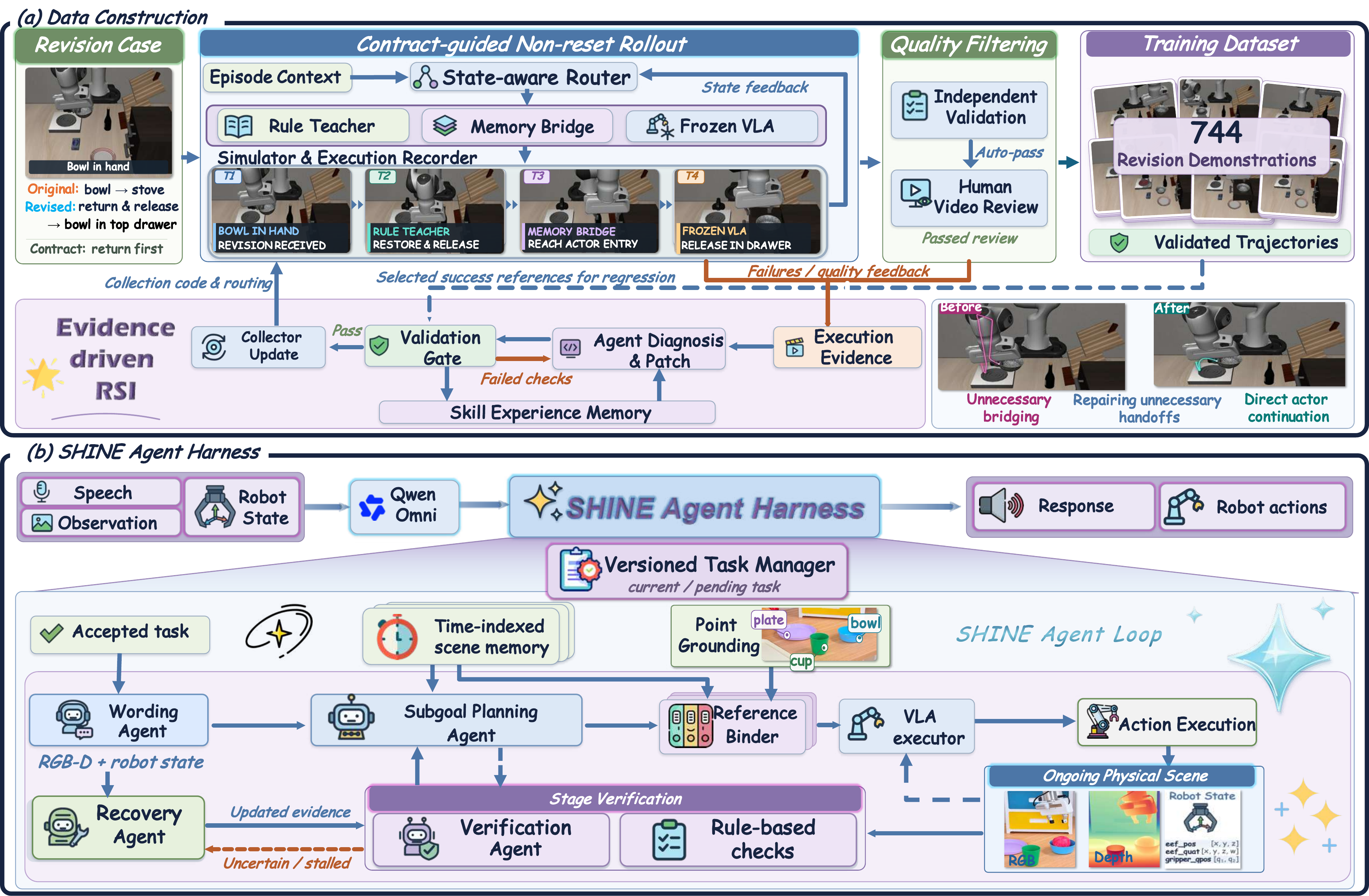}
  \captionsetup{skip=2pt}
  \caption{\textbf{Data construction and the SHINE Agent Harness.} (a) Contract-guided rollouts undergo automatic validation and human review, while failure feedback drives validated updates to the collector through RSI. The collection VLA remains frozen. (b) Task management, time-indexed scene memory, and four role-specific agents guide a fine-tuned VLA through closed-loop non-reset execution.}
  \label{fig:method}
\end{figure*}

We construct non-reset demonstrations from cases specifying the original task, interruption stage, revised instruction, and contract $C_k$ (Sec.~3.1). From the inherited switch state, the State-aware Router selects and sequences Rule Teacher routines, Memory Bridge transitions, and frozen VLA execution according to the current state and contract. Memory Bridge~\cite{huang2026roboharness} uses recorded demonstrations to establish compatible VLA handoffs when needed. Independent Validation checks contract satisfaction, followed by Human Video Review of motion quality. The dataset has 616 base and 128 additional demonstrations for difficult configurations.

\begingroup\linespread{1.06}\selectfont
RSI refines the collector through agent diagnosis and patching, using execution evidence and human review feedback to address failures and inefficient behaviors. The Validation Gate tests proposed code and routing changes on triggering cases, prior successes, and related new scenes; Collector Update applies validated changes within the tested scope. Skill Experience Memory retains applicability conditions, failure evidence, validated repairs, and counterexamples to inform subsequent diagnosis. Quality Filtering accepts trajectories, whereas the Validation Gate evaluates collector changes; VLA remains frozen.

Each accepted demonstration is annotated with subgoals derived from its task contract. Required pixel coordinates are encoded as numerical text in the current subgoal; stage-boundary annotation and coordinate computation are detailed in the appendix. We fine-tune the VLA on these demonstrations, conditioning on current observations, the full task instruction, and the current subgoal to predict recorded actions. The SHINE Agent Harness (Sec.~3.4) uses this fine-tuned executor $\pi_{\theta^\star}$ with the same input format.
\par\endgroup

\begin{table*}[!t]
\centering
\caption{\textbf{Results on LIBERO-Goal-Switch.} Direct VLA Execution uses LIBERO-trained models without the SHINE Agent Harness; SHINE-Guided VLA Execution uses fine-tuned executors within the harness. Oracle-Assisted VLA Execution provides an additional reference. FT (Base) and FT (Hard-Aug.) denote fine-tuning with the base and augmented switching demonstrations, respectively (Sec.~4.1). Metrics and revision categories follow Sec.~3.2. Category columns report Instr. SR; Macro is their unweighted mean, while overall scores are computed across all episodes. All scores are percentages ($\uparrow$). Bold and underlined values indicate the best and second-best results per column among non-Oracle methods, including ties.}
\label{tab:mag_switch_main}
\vspace{-4pt}
\begingroup
\small
\setlength{\tabcolsep}{3.5pt}
\renewcommand{\arraystretch}{1.05}
\begin{tabular*}{\textwidth}{@{\extracolsep{\fill}}ll*{9}{c}@{}}
\toprule
\multirow{2}{*}{\textbf{VLA Model}} & \multirow{2}{*}{\textbf{Training}} & \multicolumn{7}{c}{Instruction Success by Category (\%) $\uparrow$} & \multicolumn{2}{c}{Overall Success (\%) $\uparrow$} \\
\cmidrule(lr){3-9}\cmidrule(l){10-11}
 & & DR & IHR & SP & OR & FR & OC & \textbf{Macro} & Target SR & \textbf{Instr. SR} \\
\midrule
\multicolumn{11}{@{}l}{\textbf{Direct VLA Execution}}\\
OpenVLA-OFT & LIBERO & 0.00 & 0.00 & 0.00 & 0.00 & 0.00 & 0.00 & 0.00 & 0.65 & 0.00 \\
GR00T N1.7 & LIBERO & 40.00 & 55.00 & 4.92 & 0.00 & 0.57 & 0.00 & 16.75 & 10.32 & 7.14 \\
MolmoAct2 & LIBERO & 45.71 & 70.00 & 5.03 & 0.00 & 0.57 & 1.67 & 20.50 & 14.29 & 8.05 \\
SmolVLA & LIBERO & 33.33 & 62.50 & 0.55 & 0.00 & 0.00 & 0.00 & 16.06 & 4.74 & 4.22 \\
$\pi_{0.5}$ & LIBERO & 45.71 & 72.50 & 7.98 & 0.00 & 0.00 & 0.00 & 21.03 & 18.64 & 9.74 \\
\midrule
\multicolumn{11}{@{}>{\columncolor{blue!6!white}[0pt][0pt]}l}{\textcolor{blue!45!black}{\textbf{SHINE-Guided VLA Execution}}}\\
SmolVLA & FT (Base) & 65.71 & \underline{80.00} & 63.72 & 51.02 & 48.57 & \underline{30.00} & 56.50 & 62.73 & 59.22 \\
$\pi_{0.5}$ & FT (Base) & \underline{74.29} & \textbf{82.50} & \underline{69.40} & \underline{70.20} & \underline{66.86} & 23.33 & \underline{64.43} & \underline{75.00} & \underline{68.12} \\
SmolVLA & FT (Hard-Aug.) & 63.81 & \textbf{82.50} & 65.68 & 57.14 & 39.43 & \textbf{33.33} & 56.98 & 64.42 & 60.39 \\
$\pi_{0.5}$ & FT (Hard-Aug.) & \textbf{81.90} & \textbf{82.50} & \textbf{73.66} & \textbf{73.88} & \textbf{79.43} & \textbf{33.33} & \textbf{70.78} & \textbf{81.43} & \textcolor{blue!45!black}{\textbf{73.57}} \\
\midrule
\multicolumn{11}{@{}l}{\textbf{Oracle-Assisted VLA Execution}}\\
SmolVLA & FT (Hard-Aug.) & 67.62 & 90.00 & 71.26 & 77.14 & 62.29 & 66.67 & 72.50 & 74.81 & 71.23 \\
$\pi_{0.5}$ & FT (Hard-Aug.) & 83.81 & 95.00 & 74.75 & 84.08 & 80.00 & 58.33 & 79.33 & 85.06 & 77.34 \\
\bottomrule
\end{tabular*}
\endgroup
\vspace{-4pt}
\end{table*}

\vspace{-3pt}
\subsection{SHINE Agent Harness}
\label{sec:shine-agent-harness}

SHINE coordinates interaction management, time-indexed scene memory, and four role-specific agents around the fine-tuned executor $\pi_{\theta^\star}$ introduced in Sec.~3.3 (Fig.~\ref{fig:method}(b)). Revisions continue without reset from $s_{t_s}$.

\vspace{-4pt}
\paragraph{Interaction management.}
Qwen-Omni~\cite{qwen38omni} interprets spoken requests in the current scene context and generates speech responses. The Versioned Task Manager maintains current and pending tasks, handles revision, pause, resumption, and deferral, and rejects outdated planning results. Clarifications are resolved before task acceptance, while questions alone leave execution unchanged.

\vspace{-4pt}
\paragraph{Time-indexed scene memory.}
A structured memory $\mathcal M_t$ records object locations, physical relations, and verified progress with temporal provenance. Episode-start, interruption, and current records provide distinct temporal references. For stage $j$ of the accepted task associated with request $k$, let $z_{k,j}$ denote the subgoal before grounding. When grounding is required:
\begin{equation}
\begin{aligned}
r_{k,j}&=(e_{k,j},q_{k,j},\sigma_{k,j}),\\
\hat z_{k,j,t}
&=\operatorname{Bind}(z_{k,j},r_{k,j};\mathcal M_t,o_t).
\end{aligned}
\end{equation}
Here, $e$, $q$, and $\sigma$ specify the entity, point type, and temporal source. The Reference Binder resolves references using valid memory records or current Point Grounding results. Subgoals requiring no reference remain unchanged.

\vspace{-4pt}
\begingroup\linespread{1.04}\selectfont
\paragraph{Closed-loop execution.}
The Wording Agent normalizes the complete accepted task into $\tilde u_k$, preserving its goal and constraints. This wording is reused within the task. Using the normalized task, scene memory, and confirmed stage-completion events, the Subgoal Planning Agent selects and sequences execution operators from a predefined catalog whose subgoal templates are consistent with VLA training. It outputs the current subgoal and any required reference. After reference binding, the VLA predicts an action chunk $\mathbf a_t\sim\pi_{\theta^\star}(\cdot\mid o_t,\tilde u_k,\hat z_{k,j,t})$.
Stage Verification uses rule-based checks of gripper state, object--target relations, and temporal stability, and invokes the Verification Agent when additional visual assessment is needed. Confirmed completion events update memory and trigger subsequent planning. When evidence is insufficient or execution stalls, the Recovery Agent requests additional observations or bounded corrective actions. The resulting evidence is reassessed by Stage Verification to determine whether execution can advance or requires further recovery or replanning.
\par\endgroup

\section{Experiments}
\label{sec:experiments}

\renewcommand{\topfraction}{0.95}
\renewcommand{\dbltopfraction}{0.95}
\renewcommand{\textfraction}{0.05}
\setlength{\textfloatsep}{6pt plus 1pt minus 1pt}
\setlength{\floatsep}{6pt plus 1pt minus 1pt}
\setcounter{topnumber}{3}
\setcounter{dbltopnumber}{2}
\makeatletter
\setlength{\@fptop}{0pt}
\setlength{\@dblfptop}{0pt}
\makeatother

\subsection{Experimental Settings}
\label{sec:experimental-settings}

\paragraph{Baselines.}
Following the evaluation protocols and metrics defined in Sec.~\ref{sec:talk2switch-benchmark}, we compare SHINE against direct VLA execution with OpenVLA-OFT~\cite{kim2025openvlaoft}, GR00T N1.7~\cite{nvidia2026gr00tn17}, MolmoAct2~\cite{fang2026molmoact2}, SmolVLA~\cite{shukor2025smolvla}, and $\pi_{0.5}$~\cite{physicalintelligence2025pi05} for non-reset task revision. Oracle-assisted execution serves as an additional reference. For spoken interaction, we compare against ELLSA~\cite{wang2026ellsa}, RoboOmni~\cite{wang2025roboomni}, ASR, and ASR + Agent. Both ASR baselines use Whisper large-v3~\cite{radford2023whisper}. ASR passes transcriptions directly to the VLA executor, whereas ASR + Agent uses a single Qwen3.8-27B~\cite{qwen38} agent with dialogue memory and lightweight task management. The agent receives oracle coordinates and completion feedback for its selected stages. Both ASR baselines and SHINE use fine-tuned $\pi_{0.5}$ executors. Unlike ASR + Agent, SHINE grounds targets from images and scene memory and verifies stages itself, without oracle coordinates or stage-completion feedback for its selected stages.

\vspace{-4pt}
\begingroup\linespread{1.06}\selectfont
\paragraph{Implementation and training.}
The Wording Agent, Subgoal Planning Agent, Verification Agent, and Recovery Agent use Qwen3.8-27B with role-specific prompts, while Qwen-Omni handles spoken requests and responses. We fine-tune $\pi_{0.5}$ and SmolVLA-450M for 30k steps, mixing original LIBERO data with our switching demonstrations at a 1:3 ratio, following ReSteer~\cite{chen2026resteer}. Base contains 616 switching demonstrations. Hard-Aug.\ adds 128 demonstrations across 64 switching configurations on which the Base-trained $\pi_{0.5}$ achieved an Instr.\ SR of at most 40\% in an earlier evaluation, yielding 744 demonstrations in total. Demonstration annotations follow Sec.~\ref{sec:rsi-demonstrations}; further training and data-selection details are provided in the appendix.
\par\endgroup

\begin{table}[!t]
\centering
\begin{minipage}[t]{0.48\textwidth}
\vspace{0pt}
\centering
\caption{\textbf{Results on Audio-Switch.} ASR, ASR + Agent, and SHINE share a fine-tuned $\pi_{0.5}$ executor; ELLSA and RoboOmni are included as external systems. Metrics follow Sec.~3.2, and baseline configurations are described in Sec.~4.1. All scores are percentages ($\uparrow$). $\ddagger$ indicates oracle-assisted positions and stage completion for ASR + Agent. N/E denotes not separately measured; N/S denotes unsupported and not run.}
\label{tab:audioswitch_bench}
\vspace{-4pt}
\begingroup
\scriptsize
\setlength{\tabcolsep}{1pt}
\renewcommand{\arraystretch}{1.30}
\begin{tabular*}{\columnwidth}{@{\extracolsep{\fill}}llcccc>{\columncolor{blue!6!white}[\tabcolsep][0pt]\color{blue!45!black}}c@{}}
\toprule
\multirow{2}{*}{\textbf{Task}} & \multirow{2}{*}{\textbf{Metric}}
 & \multicolumn{2}{c}{\textbf{External Systems}} & \multicolumn{3}{c}{\textbf{Shared $\pi_{0.5}$ Executor}} \\
\cmidrule(lr){3-4}\cmidrule(l){5-7}
 & & \textbf{ELLSA} & \textbf{RoboOmni} & \textbf{ASR} & \textbf{ASR + Agent}$^{\ddagger}$ & \textbf{Ours} \\
\midrule
\multirow{2}{*}{\shortstack[l]{Spoken\\Execution}} & Inter. SR & 35.00 & 4.17 & 0.00 & 82.50 & 100.00 \\
 & Target SR & 35.00 & 4.17 & 100.00 & 90.00 & 100.00 \\
\cmidrule(lr){1-7}
\multirow{3}{*}{\shortstack[l]{Pause \&\\Resume}} & Inter. SR & 34.38 & 0.00 & 0.00 & 54.17 & 92.50 \\
 & Target SR & 34.38 & 0.00 & 85.83 & 88.33 & 97.50 \\
 & Instr. SR & 21.88 & 0.00 & 61.67 & 65.00 & 85.00 \\
\cmidrule(lr){1-7}
\multirow{3}{*}{Goal Revision} & Inter. SR & 0.00 & 0.83 & 0.00 & 6.67 & 95.00 \\
 & Target SR & 0.00 & 0.83 & 90.83 & 53.33 & 88.33 \\
 & Instr. SR & 0.00 & 0.00 & 68.33 & 51.67 & 88.33 \\
\cmidrule(lr){1-7}
\multirow{3}{*}{\shortstack[l]{Contextual\\Reference}} & Inter. SR & 7.50 & 0.00 & 0.00 & 65.83 & 95.00 \\
 & Target SR & 7.50 & 0.00 & 87.50 & 64.17 & 85.83 \\
 & Instr. SR & 7.50 & 0.00 & 75.00 & 60.83 & 85.83 \\
\cmidrule(lr){1-7}
\multirow{3}{*}{\shortstack[l]{Clarify \&\\Confirm}} & Inter. SR & 0.00 & 0.00 & 0.00 & 52.50 & 98.33 \\
 & Target SR & 0.00 & 0.00 & 0.00 & 70.37 & 99.07 \\
 & Instr. SR & 0.00 & 0.00 & 0.00 & 69.44 & 99.07 \\
\cmidrule(lr){1-7}
\multirow{3}{*}{\shortstack[l]{Deferred\\Execution}} & Inter. SR & 10.00 & 7.50 & 0.00 & 34.17 & 90.00 \\
 & Target SR & 10.00 & 7.50 & 49.17 & 47.50 & 90.83 \\
 & Instr. SR & 0.00 & 0.00 & 13.33 & 41.67 & 82.50 \\
\cmidrule(lr){1-7}
\multirow{3}{*}{\shortstack[l]{Non-command\\Handling}} & Inter. SR & 10.00 & 6.67 & 0.00 & 86.67 & 100.00 \\
 & Target SR & 42.86 & 0.00 & 42.86 & 95.24 & 100.00 \\
 & S--A Sep. & 0.00 & 0.00 & N/E & 95.83 & 100.00 \\
\cmidrule(lr){1-7}
Concurrent QA & QA Success & 0.00 & 0.00 & N/S & 77.78 & 96.67 \\
\bottomrule
\end{tabular*}
\endgroup
\vspace{-4pt}

\end{minipage}
\end{table}

\begin{table}[!t]
\centering
\begin{minipage}[t]{0.48\textwidth}
\vspace{0pt}
\centering
\caption{\textbf{Architecture comparison and ablations of SHINE.} (a) compares controller organizations; (b) compares scene memory, stage planning, stage verification, and recovery configurations. Scores report independent Instr.\ SR (\%, $\uparrow$) on LIBERO-Goal-Switch. $\checkmark$ indicates that the Full component is retained; $\times$ indicates replacement or disabling as named. Configurations differ beyond the marked components. $\S$ indicates that Base-Single also differs in knowledge, memory, control, and budgets.}
\label{tab:shine_ablation}
\vspace{-4pt}
\begingroup
\footnotesize
\setlength{\tabcolsep}{2pt}
\renewcommand{\arraystretch}{1.15}
\newcommand{\shinekeep}{\textcolor{black!65}{\ensuremath{\checkmark}}}
\newcommand{\shinechange}{\cellcolor{blue!10!white}\textcolor{blue!45!black}{\ensuremath{\boldsymbol{\times}}}}
\begin{tabular}{
>{\raggedright\arraybackslash}p{\dimexpr0.36\columnwidth-4pt\relax}
>{\centering\arraybackslash}p{\dimexpr0.12\columnwidth-4pt\relax}
>{\centering\arraybackslash}p{\dimexpr0.12\columnwidth-4pt\relax}
>{\centering\arraybackslash}p{\dimexpr0.12\columnwidth-4pt\relax}
>{\centering\arraybackslash}p{\dimexpr0.12\columnwidth-4pt\relax}
>{\raggedleft\arraybackslash}p{\dimexpr0.16\columnwidth-4pt\relax}}
\toprule
\multicolumn{6}{l}{\textcolor{blue!45!black}{\textbf{(a) Architecture comparison}}} \\
\textbf{Variant} & \multicolumn{4}{c}{\textbf{Controller organization}} & \textbf{Instr.\ SR} \\
\midrule
\rowcolor{blue!6!white}
\textbf{SHINE Full} & \multicolumn{4}{c}{Four role-specific agents} & \textcolor{blue!45!black}{\textbf{73.57}} \\
Base-Single$^{\S}$ & \multicolumn{4}{c}{One unified agent} & 62.21 \\
\midrule
\multicolumn{6}{l}{\textcolor{blue!45!black}{\textbf{(b) Component ablations}}} \\
\textbf{Variant} & \shortstack{\textbf{Scene}\\\textbf{mem.}} & \shortstack{\textbf{Stage}\\\textbf{plan.}} & \shortstack{\textbf{Stage}\\\textbf{verif.}} & \textbf{Recov.} & \textbf{Instr.\ SR} \\
\midrule
\rowcolor{blue!6!white}
\textbf{SHINE Full} & \shinekeep & \shinekeep & \shinekeep & \shinekeep & \textcolor{blue!45!black}{\textbf{73.57}} \\
Raw history + retrieval & \shinechange & \shinekeep & \shinekeep & \shinekeep & 64.42 \\
Generic planner & \shinekeep & \shinechange & \shinekeep & \shinekeep & 59.74 \\
Generic visual judge & \shinekeep & \shinekeep & \shinechange & \shinekeep & 54.22 \\
No recovery & \shinekeep & \shinekeep & \shinekeep & \shinechange & 70.78 \\
\bottomrule
\end{tabular}
\endgroup

\end{minipage}
\par\vspace{\floatsep}
\centering
\begin{minipage}[t]{0.48\textwidth}
\vspace{0pt}
\centering
\caption{\textbf{SmolVLA training ablations.} Additions in the first three rows are cumulative. All rows use Hard-Aug. except the last. Bold indicates the best result.}
\label{tab:smolvla_training_ablation}
\vspace{-4pt}
\begingroup
\small
\setlength{\tabcolsep}{8pt}
\renewcommand{\arraystretch}{1.10}
\begin{tabular}{p{\dimexpr0.65\columnwidth-16pt\relax}>{\raggedleft\arraybackslash}p{\dimexpr0.35\columnwidth-16pt\relax}}
\toprule
\textbf{Training configuration} & \textbf{Instr. SR (\%)} $\uparrow$ \\
\midrule
Full task only & 51.88 \\
\quad + Subgoal & 56.96 \\
\rowcolor{blue!6!white}
\quad \textcolor{blue!45!black}{\textbf{+ Coordinates (Ours)}} & \textcolor{blue!45!black}{\textbf{60.39}} \\
\midrule
Ours w/o Hard-Aug. & 59.22 \\
\bottomrule
\end{tabular}
\endgroup
\vspace{-3pt}

\end{minipage}
\end{table}

\begin{table*}[!t]
  \centering
  \begin{minipage}[t]{\columnwidth}
    \vspace{0pt}
\centering
\caption{\textbf{Real-world text-guided task switching.} Metrics and revision categories follow Sec.~\ref{sec:talk2switch-benchmark}. Task IDs denote object--destination pairs: $t_1$, Orange $\to$ Bowl; $t_2$, Orange $\to$ Plate; $t_3$, Cup $\to$ Tray; $t_4$, Cup $\to$ Drawer; $t_5$, Bowl $\to$ Plate. Values are percentages over 20 trials per category per method.}
\label{tab:realworld_switch}
\vspace{-4pt}
\resizebox{\columnwidth}{!}{%
\setlength{\tabcolsep}{3pt}\renewcommand{\arraystretch}{1.15}\begin{tabular}{@{}lcc>{\columncolor{blue!6!white}}c>{\columncolor{blue!6!white}}c@{}}
\toprule
\multirow{2}{*}{\textbf{Test Case}} & \multicolumn{2}{c}{$\boldsymbol{\pi}_{0.5}$} & \multicolumn{2}{>{\columncolor{blue!6!white}}c}{\textbf{SHINE}-$\boldsymbol{\pi}_{0.5}$ \textbf{(Ours)}} \\
\cmidrule(lr){2-3}\cmidrule(l){4-5}
& \textbf{Target SR} & \textbf{Instr. SR} & \textbf{Target SR} & \textbf{Instr. SR} \\
\midrule
DR --- Pregrasp ($t_1\to t_3$) & 70 & 60 & 80 & 75 \\
IHR --- Transport ($t_1\to t_2$) & 50 & 40 & 85 & 85 \\
SP --- Post-place ($t_5\to t_1$) & 40 & 35 & 80 & 70 \\
OR --- Transport ($t_1\to t_3$) & 20 & 10 & 70 & 65 \\
FR --- Drawer-open ($t_4\to t_3$) & 0 & 0 & 40 & 35 \\
OC --- Pregrasp ($t_1\to [t_3,t_2]$) & 5 & 0 & 40 & 30 \\
\midrule
\textbf{Macro SR (\%) $\uparrow$} & \textbf{30.8} & \textbf{24.2} & \textbf{65.8} & \textbf{60.0} \\
\bottomrule
\end{tabular}%
}

  \end{minipage}\hfill
  \begin{minipage}[t]{\columnwidth}
    \vspace{0pt}
    \centering
    \includegraphics[width=\linewidth]{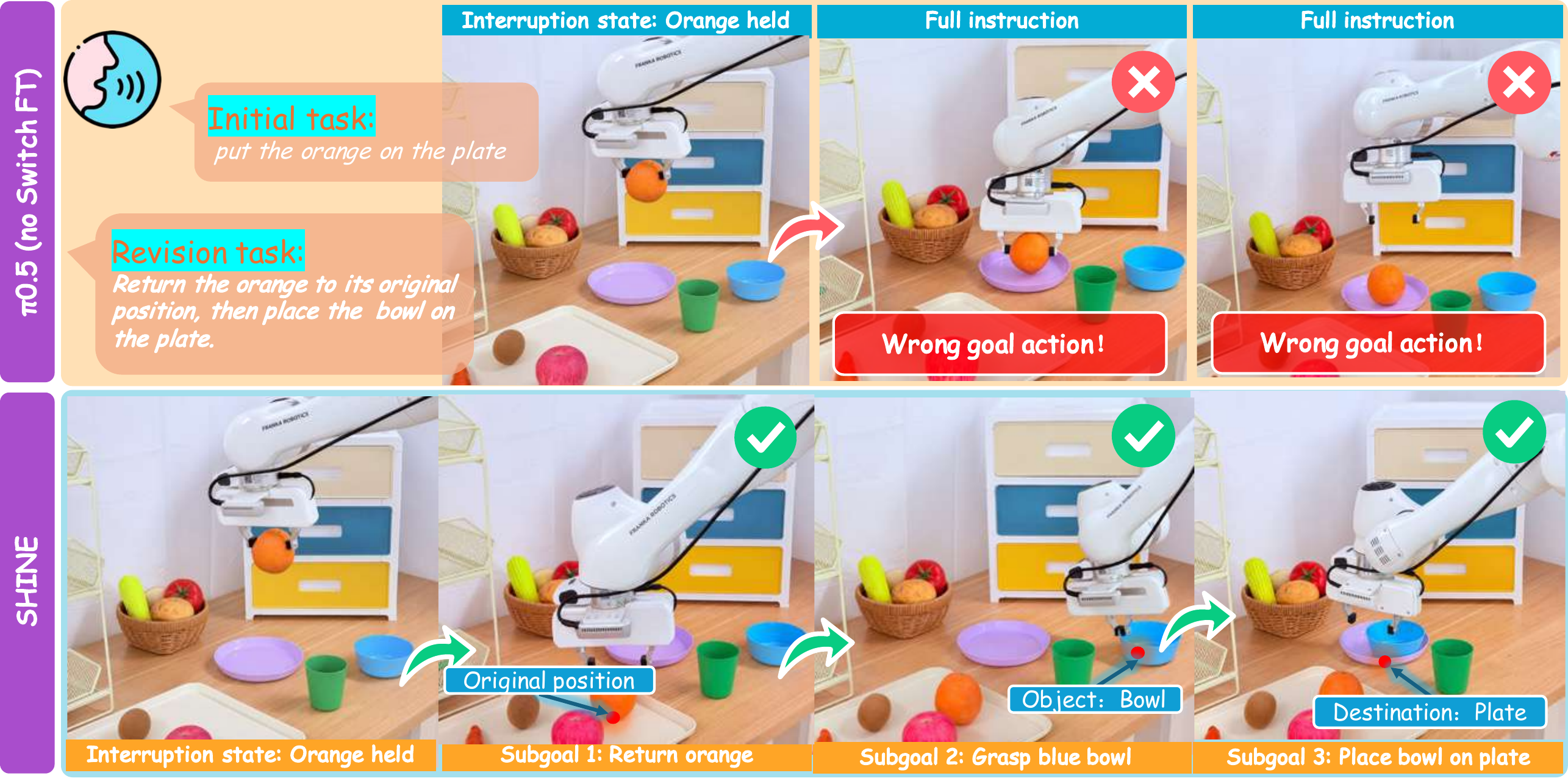}
    \captionsetup{skip=5pt}
    \captionof{figure}{\textbf{Real-world object restoration.}
    SHINE follows the revised instruction, whereas
    $\pi_{0.5}$ fine-tuned only on base tasks continues
    the original task. SHINE first returns the held orange to its original position, then places the bowl on the plate.}
    \label{fig:real-robot-visualization}
  \end{minipage}
\end{table*}

\subsection{Main Results}
\label{sec:main-results}

\begingroup\linespread{1.02}\selectfont
\paragraph{Non-reset task revision and robustness.}
We evaluate whether SHINE satisfies revision contracts from inherited switch states. As shown in Table~\ref{tab:mag_switch_main}, SHINE with the Hard-Aug.\ executors improves Instr.\ SR over direct execution by 63.83 and 56.17 percentage points for $\pi_{0.5}$ and SmolVLA, respectively. For $\pi_{0.5}$, gains are particularly pronounced in state preservation, object restoration, and fixture rollback. These improvements are consistent with SHINE's design: time-indexed scene memory grounds historical references, subgoal planning incorporates revision constraints, and stage verification checks physical completion. Ordered composition remains the hardest category, with 33.33\% Instr.\ SR for both SHINE variants. This category requires completing multiple subgoals in the prescribed order while satisfying constraints that remain applicable during subsequent actions. A failure at any stage can therefore prevent full instruction satisfaction, even when other subgoals are achieved. To assess robustness, we further evaluate layout, camera, and language perturbations. SHINE improves Instr.\ SR over direct execution across all three factors; detailed results and protocols are provided in the appendix.
\par\endgroup

\paragraph{Spoken interaction.}
As shown in Table~\ref{tab:audioswitch_bench}, SHINE improves Inter.\ SR over ASR + Agent across all seven scored interaction types, particularly in goal revision and deferred task management. This pattern is consistent with SHINE's task-management design: the Versioned Task Manager separates current and pending tasks, while planning and verification use scene memory and execution progress to guide the execution of accepted requests. On goal revision, SHINE improves Instr.\ SR over direct ASR by 20.00 percentage points, whereas Target SR decreases by 2.50 percentage points. Longer execution and added latency may contribute to this small decrease by creating more opportunities for errors while executing the revised task.

\subsection{Ablation Studies}
\label{sec:ablation-study}

\paragraph{Harness design.}
Full achieves the highest Instr.\ SR among the configurations in Table~\ref{tab:shine_ablation}. Base-Single retains the same 22 skills, visual observations, and autonomous checks and retries, but uses one generic prompt to organize execution. Reasoning and execution traces accumulate in a shared context, requiring the agent to reconstruct task-relevant state and temporal references from raw history. Full achieves 73.57\% Instr.\ SR versus 62.21\% for Base-Single, an advantage of 11.36 percentage points. Raw-history retrieval trails Full by 9.16 percentage points, supporting structured references that distinguish objects, temporal sources, and validity. Generic planning scores 13.83 percentage points lower; observed conflicts between generated plans and validation rules highlight the need to align revision constraints with trained skill interfaces. The generic visual judge trails Full by 19.35 percentage points, consistent with the value of task-specific gripper, geometric, and stability checks for distinguishing apparent progress from physical completion. Removing recovery lowers Instr.\ SR by 2.79 percentage points, showing the benefit of observation updates, corrective actions, replanning, and handoff support when execution cannot advance normally. These comparisons support grounding revision contracts in time-indexed scene memory and verified execution progress.

\vspace{-4pt}
\paragraph{Executor training.}
Table~\ref{tab:smolvla_training_ablation} shows that explicit subgoal and spatial conditioning improve instruction satisfaction over full-task-only training. Adding subgoal labels raises Instr.\ SR by 5.08 percentage points, making the next required operation explicit. Coordinate conditioning adds another 3.43 percentage points, specifying spatial targets, including locations referenced from earlier scene states. With both retained, Hard-Aug.\ improves Instr.\ SR over Base by 1.17 percentage points, extending coverage with 128 additional demonstrations of difficult switching configurations. The complete configuration achieves 60.39\% Instr.\ SR, outperforming full-task-only training by 8.51 percentage points and supporting executor conditioning on both what to do next and where to act.

\vspace{2pt}
\subsection{Real-World Experiments}
\label{sec:real-world-experiments}

\paragraph{Experimental Setup and Protocol.}
We evaluate SHINE on a Franka Research 3 robot with scene and wrist cameras. The training set comprises 100 base-task demonstrations and 120 task-switching demonstrations, with 20 switching demonstrations per category. Following the simulation pipeline, trajectories are segmented into subgoals and annotated with image-space grounding coordinates. Both SHINE's executor and the direct $\pi_{0.5}$ baseline are fine-tuned on base-task demonstrations. SHINE's executor is additionally fine-tuned on the 120 task-switching demonstrations. All revisions are issued as text instructions, and execution continues within the same episode without environment resets. We evaluate each method on 20 trials per category, yielding 120 trials per method and 240 in total. Table~\ref{tab:realworld_switch} reports Target SR and Instr.\ SR, defined in Sec.~3.2, and their unweighted macro-averages across the six categories.

\vspace{-4pt}
\paragraph{Results and Behavioral Analysis.}
SHINE improves both metrics across all six categories (Table~\ref{tab:realworld_switch}), achieving macro-averaged Target SR and Instr.\ SR of 65.8\% and 60.0\%, compared with 30.8\% and 24.2\% for $\pi_{0.5}$. For IHR, Target SR increases from 50\% to 85\%, and Instr.\ SR from 40\% to 85\%. OR shows the largest Instr.\ SR gain, from 10\% to 65\%, alongside a Target SR increase from 20\% to 70\%. 
Figure~\ref{fig:real-robot-visualization} provides a qualitative OR example. FR and OC remain challenging, with Instr.\ SRs of 35\% and 30\%, respectively. The results of real-world evaluation with spoken instructions are provided in the appendix.

\section{Conclusion}
\label{sec:conclusion}
We introduced Talk2Switch, a benchmark for spoken interaction and non-reset task revision that distinguishes goal achievement from full instruction satisfaction. We proposed SHINE, which combines role-specific agents and time-indexed scene memory to guide a VLA executor fine-tuned on demonstrations collected through an RSI pipeline. Simulation and real-world experiments show improved instruction satisfaction, while Audio-Switch results demonstrate more reliable spoken interaction. These findings highlight the value of coordinating interaction history and physical constraints when acting on evolving user intent. Ordered compositions remain challenging, motivating future work on reliable execution of longer subgoal sequences under persistent constraints. Constraint complexity also matters. The present evaluation leaves richer process requirements, such as task completion deadlines and finer-grained conditions on intermediate states, for future investigation.

{
    \small
    \bibliographystyle{ieeenat_fullname_ordered}
    \bibliography{main}

\begin{thebibliography}{44}
\providecommand{\natexlab}[1]{#1}
\providecommand{\url}[1]{\texttt{#1}}
\expandafter\ifx\csname urlstyle\endcsname\relax
  \providecommand{\doi}[1]{doi: #1}\else
  \providecommand{\doi}{doi: \begingroup \urlstyle{rm}\Url}\fi

\bibitem[Kim et~al.(2025{\natexlab{a}})Kim, Finn, and Liang]{kim2025openvlaoft}
Moo~Jin Kim, Chelsea Finn, and Percy Liang.
\newblock Fine-tuning vision-language-action models: Optimizing speed and success.
\newblock In \emph{Robotics: Science and Systems}, 2025{\natexlab{a}}.

\bibitem[{Physical Intelligence} et~al.(2025){Physical Intelligence}, Black, Brown, Darpinian, Dhabalia, Driess, Esmail, Equi, Finn, Fusai, Galliker, Ghosh, Groom, Hausman, Ichter, Jakubczak, Jones, Ke, LeBlanc, Levine, Li-Bell, Mothukuri, Nair, Pertsch, Ren, Shi, Smith, Springenberg, Stachowicz, Tanner, Vuong, Walke, Walling, Wang, Yu, and Zhilinsky]{physicalintelligence2025pi05}
{Physical Intelligence}, Kevin Black, Noah Brown, James Darpinian, Karan Dhabalia, Danny Driess, Adnan Esmail, Michael Equi, Chelsea Finn, Niccolo Fusai, Manuel~Y. Galliker, Dibya Ghosh, Lachy Groom, Karol Hausman, Brian Ichter, Szymon Jakubczak, Tim Jones, Liyiming Ke, Devin LeBlanc, Sergey Levine, Adrian Li-Bell, Mohith Mothukuri, Suraj Nair, Karl Pertsch, Allen~Z. Ren, Lucy~Xiaoyang Shi, Laura Smith, Jost~Tobias Springenberg, Kyle Stachowicz, James Tanner, Quan Vuong, Homer Walke, Anna Walling, Haohuan Wang, Lili Yu, and Ury Zhilinsky.
\newblock $\pi_{0.5}$: a vision-language-action model with open-world generalization.
\newblock \emph{arXiv preprint arXiv:2504.16054}, 2025.

\bibitem[{NVIDIA} et~al.(2025){NVIDIA}, Bjorck, Casta{\~n}eda, Cherniadev, Da, Ding, Fan, Fang, Fox, Hu, Huang, Jang, Jiang, Kautz, Kundalia, Lao, Li, Lin, Lin, Liu, Llontop, Magne, Mandlekar, Narayan, Nasiriany, Reed, Tan, Wang, Wang, Wang, Wang, Xiang, Xie, Xu, Xu, Ye, Yu, Zhang, Zhang, Zhao, Zheng, and Zhu]{nvidia2025gr00t}
{NVIDIA}, Johan Bjorck, Fernando Casta{\~n}eda, Nikita Cherniadev, Xingye Da, Runyu Ding, Linxi~{``}Jim{''} Fan, Yu Fang, Dieter Fox, Fengyuan Hu, Spencer Huang, Joel Jang, Zhenyu Jiang, Jan Kautz, Kaushil Kundalia, Lawrence Lao, Zhiqi Li, Zongyu Lin, Kevin Lin, Guilin Liu, Edith Llontop, Loic Magne, Ajay Mandlekar, Avnish Narayan, Soroush Nasiriany, Scott Reed, You~Liang Tan, Guanzhi Wang, Zu Wang, Jing Wang, Qi Wang, Jiannan Xiang, Yuqi Xie, Yinzhen Xu, Zhenjia Xu, Seonghyeon Ye, Zhiding Yu, Ao Zhang, Hao Zhang, Yizhou Zhao, Ruijie Zheng, and Yuke Zhu.
\newblock {GR00T N1}: An open foundation model for generalist humanoid robots.
\newblock \emph{arXiv preprint arXiv:2503.14734}, 2025.

\bibitem[Shukor et~al.(2025)Shukor, Aubakirova, Capuano, Kooijmans, Palma, Zouitine, Aractingi, Pascal, Russi, Marafioti, Alibert, Cord, Wolf, and Cadene]{shukor2025smolvla}
Mustafa Shukor, Dana Aubakirova, Francesco Capuano, Pepijn Kooijmans, Steven Palma, Adil Zouitine, Michel Aractingi, Caroline Pascal, Martino Russi, Andres Marafioti, Simon Alibert, Matthieu Cord, Thomas Wolf, and Remi Cadene.
\newblock {SmolVLA}: A vision-language-action model for affordable and efficient robotics.
\newblock \emph{arXiv preprint arXiv:2506.01844}, 2025.

\bibitem[Kim et~al.(2025{\natexlab{b}})Kim, Pertsch, Karamcheti, Xiao, Balakrishna, Nair, Rafailov, Foster, Sanketi, Vuong, Kollar, Burchfiel, Tedrake, Sadigh, Levine, Liang, and Finn]{kim2024openvla}
Moo~Jin Kim, Karl Pertsch, Siddharth Karamcheti, Ted Xiao, Ashwin Balakrishna, Suraj Nair, Rafael Rafailov, Ethan~P Foster, Pannag~R Sanketi, Quan Vuong, Thomas Kollar, Benjamin Burchfiel, Russ Tedrake, Dorsa Sadigh, Sergey Levine, Percy Liang, and Chelsea Finn.
\newblock {OpenVLA}: An open-source vision-language-action model.
\newblock In \emph{Proceedings of The 8th Conference on Robot Learning}, pages 2679--2713. PMLR, 2025{\natexlab{b}}.

\bibitem[Black et~al.(2025)Black, Brown, Driess, Esmail, Equi, Finn, Fusai, Groom, Hausman, Ichter, Jakubczak, Jones, Ke, Levine, Li-Bell, Mothukuri, Nair, Pertsch, Shi, Tanner, Vuong, Walling, Wang, and Zhilinsky]{black2025pi0}
Kevin Black, Noah Brown, Danny Driess, Adnan Esmail, Michael Equi, Chelsea Finn, Niccolo Fusai, Lachy Groom, Karol Hausman, Brian Ichter, Szymon Jakubczak, Tim Jones, Liyiming Ke, Sergey Levine, Adrian Li-Bell, Mohith Mothukuri, Suraj Nair, Karl Pertsch, Lucy~Xiaoyang Shi, James Tanner, Quan Vuong, Anna Walling, Haohuan Wang, and Ury Zhilinsky.
\newblock $\pi_0$: A vision-language-action flow model for general robot control.
\newblock In \emph{Robotics: Science and Systems}, 2025.

\bibitem[Zhang et~al.(2027)Zhang, Wang, Gao, Su, Dai, Zhou, Lu, and Tang]{zhang2027clap}
Chubin Zhang, Jianan Wang, Zifeng Gao, Yue Su, Tianru Dai, Cai Zhou, Jiwen Lu, and Yansong Tang.
\newblock {CLAP}: Contrastive latent action pretraining for learning vision-language-action models from human videos.
\newblock \emph{IEEE Transactions on Robotics}, 2027.
\newblock arXiv:2601.04061.

\bibitem[Lu et~al.(2026{\natexlab{a}})Lu, Guo, Zhang, Zhou, Jiang, Gao, Tang, and Wang]{lu2026vlarl}
Guanxing Lu, Wenkai Guo, Chubin Zhang, Yuheng Zhou, Haonan Jiang, Zifeng Gao, Yansong Tang, and Ziwei Wang.
\newblock {VLA-RL}: Towards masterful and general robotic manipulation with scalable reinforcement learning.
\newblock In \emph{IEEE/RSJ International Conference on Intelligent Robots and Systems}, 2026{\natexlab{a}}.

\bibitem[Lu et~al.(2026{\natexlab{b}})Lu, Zhao, Lin, Zhang, and Tang]{lu2026hiors}
Guanxing Lu, Rui Zhao, Haitao Lin, He Zhang, and Yansong Tang.
\newblock Human-in-the-loop online rejection sampling for robotic manipulation.
\newblock In \emph{IEEE/RSJ International Conference on Intelligent Robots and Systems}, 2026{\natexlab{b}}.

\bibitem[Ma et~al.(2026)Ma, Zhang, Wang, Wang, Wu, Wang, Tian, Zhu, and Tang]{ma2026safepruner}
Shilin Ma, Chubin Zhang, Changyuan Wang, Yuji Wang, Yue Wu, Zixuan Wang, Jingqi Tian, Zheng Zhu, and Yansong Tang.
\newblock {SAFE-Pruner}: Semantic attention-guided future-aware token pruning for efficient vision-language-action manipulation.
\newblock In \emph{European Conference on Computer Vision}, 2026.

\bibitem[Shi et~al.(2026)Shi, Xie, Liu, Sun, Liu, Wang, Zhou, Fan, Zhang, and Huang]{shi2026memoryvla}
Hao Shi, Bin Xie, Yingfei Liu, Lin Sun, Fengrong Liu, Tiancai Wang, Erjin Zhou, Haoqiang Fan, Xiangyu Zhang, and Gao Huang.
\newblock {MemoryVLA}: Perceptual-cognitive memory in vision-language-action models for robotic manipulation.
\newblock In \emph{International Conference on Learning Representations}, 2026.

\bibitem[Liu et~al.(2023{\natexlab{a}})Liu, Zhu, Gao, Feng, Liu, Zhu, and Stone]{liu2023libero}
Bo Liu, Yifeng Zhu, Chongkai Gao, Yihao Feng, Qiang Liu, Yuke Zhu, and Peter Stone.
\newblock {LIBERO}: Benchmarking knowledge transfer for lifelong robot learning.
\newblock In \emph{Advances in Neural Information Processing Systems}, 2023{\natexlab{a}}.

\bibitem[Fei et~al.(2026)Fei, Wang, Shi, Dai, Cai, Qian, Ji, He, Zhang, Fei, Fu, Gong, and Qiu]{fei2026liberoplus}
Senyu Fei, Siyin Wang, Junhao Shi, Zihao Dai, Jikun Cai, Pengfang Qian, Li Ji, Xinzhe He, Shiduo Zhang, Zhaoye Fei, Jinlan Fu, Jingjing Gong, and Xipeng Qiu.
\newblock {LIBERO-Plus}: A progressive robustness benchmark for visual-language-action models.
\newblock In \emph{Proceedings of the IEEE/CVF Conference on Computer Vision and Pattern Recognition}, pages 38574--38583, 2026.

\bibitem[Zhou et~al.(2026)Zhou, Xu, Tie, Chen, Zhang, Chu, Zhou, and Sun]{zhou2026liberopro}
Xueyang Zhou, Yangming Xu, Guiyao Tie, Yongchao Chen, Guowen Zhang, Duanfeng Chu, Pan Zhou, and Lichao Sun.
\newblock {LIBERO-PRO}: Towards robust and fair evaluation of vision-language-action models beyond memorization.
\newblock \emph{arXiv preprint arXiv:2510.03827}, 2026.

\bibitem[Cui et~al.(2023)Cui, Karamcheti, Palleti, Shivakumar, Liang, and Sadigh]{cui2023lilac}
Yuchen Cui, Siddharth Karamcheti, Raj Palleti, Nidhya Shivakumar, Percy Liang, and Dorsa Sadigh.
\newblock ``{No}, to the right'' -- online language corrections for robotic manipulation via shared autonomy.
\newblock In \emph{ACM/IEEE International Conference on Human-Robot Interaction}, 2023.

\bibitem[Liu et~al.(2023{\natexlab{b}})Liu, Chen, Zhu, Swaminathan, Kolobov, and Cheng]{liu2023olaf}
Huihan Liu, Alice Chen, Yuke Zhu, Adith Swaminathan, Andrey Kolobov, and Ching-An Cheng.
\newblock Interactive robot learning from verbal correction.
\newblock \emph{arXiv preprint arXiv:2310.17555}, 2023{\natexlab{b}}.

\bibitem[Shi et~al.(2024)Shi, Hu, Zhao, Sharma, Pertsch, Luo, Levine, and Finn]{shi2024yell}
Lucy~Xiaoyang Shi, Zheyuan Hu, Tony~Z. Zhao, Archit Sharma, Karl Pertsch, Jianlan Luo, Sergey Levine, and Chelsea Finn.
\newblock Yell at your robot: Improving on-the-fly from language corrections.
\newblock \emph{arXiv preprint arXiv:2403.12910}, 2024.

\bibitem[Shi et~al.(2025)Shi, Ichter, Equi, Ke, Pertsch, Vuong, Tanner, Walling, Wang, Fusai, Li-Bell, Driess, Groom, Levine, and Finn]{shi2025hirobot}
Lucy~Xiaoyang Shi, Brian Ichter, Michael Equi, Liyiming Ke, Karl Pertsch, Quan Vuong, James Tanner, Anna Walling, Haohuan Wang, Niccolo Fusai, Adrian Li-Bell, Danny Driess, Lachy Groom, Sergey Levine, and Chelsea Finn.
\newblock {Hi Robot}: Open-ended instruction following with hierarchical vision-language-action models.
\newblock \emph{arXiv preprint arXiv:2502.19417}, 2025.

\bibitem[Li et~al.(2025)Li, Zhao, Che, Liao, Wu, Xu, Ren, Jin, Liu, and Tang]{li2025switchvla}
Meng Li, Zhen Zhao, Zhengping Che, Fei Liao, Kun Wu, Zhiyuan Xu, Pei Ren, Zhao Jin, Ning Liu, and Jian Tang.
\newblock {SwitchVLA}: Execution-aware task switching for vision-language-action models.
\newblock \emph{arXiv preprint arXiv:2506.03574}, 2025.

\bibitem[Chen et~al.(2026)Chen, Tian, Wang, Joffe, Lin, Chen, Karamcheti, and Xu]{chen2026resteer}
Zhenyang Chen, Alan Tian, Liquan Wang, Benjamin Joffe, Yingyan~Celine Lin, Yuxiao Chen, Siddharth Karamcheti, and Danfei Xu.
\newblock {ReSteer}: Quantifying and refining the steerability of multitask robot policies.
\newblock \emph{arXiv preprint arXiv:2603.17300}, 2026.

\bibitem[Wang et~al.(2026{\natexlab{a}})Wang, Feng, Shi, Wu, Li, and Manocha]{wang2026causeway}
Qingzi Wang, Kaixi Feng, Guangyao Shi, Xiyang Wu, Ang Li, and Dinesh Manocha.
\newblock Causeway: Restoring task accessibility for instruction switching in {VLA} policies.
\newblock \emph{arXiv preprint arXiv:2609.30913}, 2026{\natexlab{a}}.

\bibitem[Zhao et~al.(2025)Zhao, Ding, Zhang, Gong, Bai, Zhao, and Wang]{zhao2025vlas}
Wei Zhao, Pengxiang Ding, Min Zhang, Zhefei Gong, Shuanghao Bai, Han Zhao, and Donglin Wang.
\newblock {VLAS}: Vision-language-action model with speech instructions for customized robot manipulation.
\newblock In \emph{International Conference on Learning Representations}, 2025.

\bibitem[Wang et~al.(2025)Wang, Fu, Liu, He, Wu, Shi, Huang, Fei, Gong, Wu, Jiang, Ng, Chua, and Qiu]{wang2025roboomni}
Siyin Wang, Jinlan Fu, Feihong Liu, Xinzhe He, Huangxuan Wu, Junhao Shi, Kexin Huang, Zhaoye Fei, Jingjing Gong, Zuxuan Wu, Yu-Gang Jiang, See-Kiong Ng, Tat-Seng Chua, and Xipeng Qiu.
\newblock {RoboOmni}: Proactive robot manipulation in omni-modal context.
\newblock \emph{arXiv preprint arXiv:2510.23763}, 2025.

\bibitem[Nie et~al.(2026)Nie, Deng, Wang, Liu, and Wang]{nie2026hear}
Chang Nie, Tianchen Deng, Guangming Wang, Zhe Liu, and Hesheng Wang.
\newblock Towards the vision-sound-language-action paradigm: The {HEAR} framework for sound-centric manipulation.
\newblock \emph{arXiv preprint arXiv:2603.16086}, 2026.

\bibitem[Wang et~al.(2026{\natexlab{b}})Wang, Yu, Chen, Tian, Zhang, Lu, and Zhang]{wang2026ellsa}
Siyin Wang, Wenyi Yu, Xianzhao Chen, Xiaohai Tian, Jun Zhang, Lu Lu, and Chao Zhang.
\newblock End-to-end listen, look, speak and act.
\newblock \emph{arXiv preprint arXiv:2510.16756}, 2026{\natexlab{b}}.

\bibitem[Liu et~al.(2025)Liu, Fu, Yan, Wu, Gao, Zhang, Dong, Qian, Luo, Yang, Li, Cai, Shen, Jiang, Cao, Sun, Shan, and He]{liu2025vitae}
Xiaoyu Liu, Chaoyou Fu, Chi Yan, Chu Wu, Haihan Gao, Yi-Fan Zhang, Shaoqi Dong, Cheng Qian, Bin Luo, Xiuyong Yang, Guanwu Li, Yusheng Cai, Yunhang Shen, Deqiang Jiang, Haoyu Cao, Xing Sun, Caifeng Shan, and Ran He.
\newblock {VITA-E}: Natural embodied interaction with concurrent seeing, hearing, speaking, and acting.
\newblock \emph{arXiv preprint arXiv:2510.21817}, 2025.

\bibitem[Ichter et~al.(2023)Ichter, Brohan, Chebotar, Finn, Hausman, Herzog, Ho, Ibarz, Irpan, Jang, Julian, Kalashnikov, Levine, Lu, Parada, Rao, Sermanet, Toshev, Vanhoucke, Xia, Xiao, Xu, Yan, Brown, Ahn, Cortes, Sievers, Tan, Xu, Reyes, Rettinghouse, Quiambao, Pastor, Luu, Lee, Kuang, Jesmonth, Joshi, Jeffrey, Ruano, Hsu, Gopalakrishnan, David, Zeng, and Fu]{ichter2023saycan}
Brian Ichter, Anthony Brohan, Yevgen Chebotar, Chelsea Finn, Karol Hausman, Alexander Herzog, Daniel Ho, Julian Ibarz, Alex Irpan, Eric Jang, Ryan Julian, Dmitry Kalashnikov, Sergey Levine, Yao Lu, Carolina Parada, Kanishka Rao, Pierre Sermanet, Alexander~T Toshev, Vincent Vanhoucke, Fei Xia, Ted Xiao, Peng Xu, Mengyuan Yan, Noah Brown, Michael Ahn, Omar Cortes, Nicolas Sievers, Clayton Tan, Sichun Xu, Diego Reyes, Jarek Rettinghouse, Jornell Quiambao, Peter Pastor, Linda Luu, Kuang-Huei Lee, Yuheng Kuang, Sally Jesmonth, Nikhil~J. Joshi, Kyle Jeffrey, Rosario~Jauregui Ruano, Jasmine Hsu, Keerthana Gopalakrishnan, Byron David, Andy Zeng, and Chuyuan~Kelly Fu.
\newblock Do as {I} can, not as {I} say: Grounding language in robotic affordances.
\newblock In \emph{Proceedings of the 6th Conference on Robot Learning}, pages 287--318, 2023.

\bibitem[Liang et~al.(2023)Liang, Huang, Xia, Xu, Hausman, Ichter, Florence, and Zeng]{liang2023codeaspolicies}
Jacky Liang, Wenlong Huang, Fei Xia, Peng Xu, Karol Hausman, Brian Ichter, Pete Florence, and Andy Zeng.
\newblock Code as policies: Language model programs for embodied control.
\newblock In \emph{IEEE International Conference on Robotics and Automation}, pages 9493--9500, 2023.

\bibitem[Huang et~al.(2023)Huang, Xia, Xiao, Chan, Liang, Florence, Zeng, Tompson, Mordatch, Chebotar, Sermanet, Brown, Jackson, Luu, Levine, Hausman, and Ichter]{huang2023innermonologue}
Wenlong Huang, Fei Xia, Ted Xiao, Harris Chan, Jacky Liang, Pete Florence, Andy Zeng, Jonathan Tompson, Igor Mordatch, Yevgen Chebotar, Pierre Sermanet, Noah Brown, Tomas Jackson, Linda Luu, Sergey Levine, Karol Hausman, and Brian Ichter.
\newblock Inner monologue: Embodied reasoning through planning with language models.
\newblock In \emph{Proceedings of the 6th Conference on Robot Learning}, pages 1769--1782, 2023.

\bibitem[Lu et~al.(2025)Lu, Wang, Liu, Lu, and Tang]{lu2025thinkbot}
Guanxing Lu, Ziwei Wang, Changliu Liu, Jiwen Lu, and Yansong Tang.
\newblock {ThinkBot}: Embodied instruction following with thought chain reasoning.
\newblock In \emph{International Conference on Learning Representations}, 2025.

\bibitem[Zhang et~al.(2026)Zhang, Zhang, Gao, Li, Liu, Nie, Zhu, Qiu, Yan, Liu, Tang, Rao, Fang, Wei, Wang, Ding, and Yu]{zhang2026harnessvla}
Yixian Zhang, Huanming Zhang, Feng Gao, Xiao Li, Zhihao Liu, Yi Nie, Chunyang Zhu, Jiaxing Qiu, Yuchen Yan, Jiyuan Liu, Wenhao Tang, Jiaji Rao, Zhengru Fang, Changxu Wei, Yu Wang, Wenbo Ding, and Chao Yu.
\newblock Harness {VLA}: Steering frozen {VLAs} into reliable manipulation primitives via memory-guided agents.
\newblock \emph{arXiv preprint arXiv:2607.08448}, 2026.

\bibitem[Huang et~al.(2026)Huang, Li, Hu, Qi, Xiao, Coates, Cao, Zhang, and Zhang]{huang2026roboharness}
Jinbang Huang, Zhiyuan Li, Yuanzhao Hu, Ran Qi, Yixin Xiao, Mark Coates, Tongtong Cao, Zhanguang Zhang, and Yingxue Zhang.
\newblock {RoboHarness}: Memory-driven orchestration of heterogeneous robot policies for long-horizon planning.
\newblock \emph{arXiv preprint arXiv:2607.18060}, 2026.

\bibitem[Wang et~al.(2027)Wang, Yu, Wang, Zhu, Dong, Hu, Liu, Yu, and Tang]{wang2027sage}
Yuji Wang, Jilin Yu, Xiaoyu Wang, Tianrui Zhu, Jiajun Dong, Teng Hu, Yi Liu, Dianhai Yu, and Yansong Tang.
\newblock Skill-routed agentic delegation for tool-integrated visual reasoning.
\newblock In \emph{AAAI Conference on Artificial Intelligence}, 2027.
\newblock arXiv:2612.11154.

\bibitem[Mandlekar et~al.(2023)Mandlekar, Nasiriany, Wen, Akinola, Narang, Fan, Zhu, and Fox]{mandlekar2023mimicgen}
Ajay Mandlekar, Soroush Nasiriany, Bowen Wen, Iretiayo Akinola, Yashraj Narang, Linxi Fan, Yuke Zhu, and Dieter Fox.
\newblock {MimicGen}: A data generation system for scalable robot learning using human demonstrations.
\newblock In \emph{Conference on Robot Learning}, 2023.

\bibitem[Liu et~al.(2023{\natexlab{c}})Liu, Bahety, and Song]{liu2023reflect}
Zeyi Liu, Arpit Bahety, and Shuran Song.
\newblock {REFLECT}: Summarizing robot experiences for failure explanation and correction.
\newblock In \emph{Proceedings of the 7th Conference on Robot Learning}, pages 3468--3484, 2023{\natexlab{c}}.

\bibitem[Guo et~al.(2023)Guo, Wang, Zha, and Chen]{guo2023doremi}
Yanjiang Guo, Yen-Jen Wang, Lihan Zha, and Jianyu Chen.
\newblock {DoReMi}: Grounding language model by detecting and recovering from plan-execution misalignment.
\newblock \emph{arXiv preprint arXiv:2307.00329}, 2023.

\bibitem[Duan et~al.(2024)Duan, Pumacay, Kumar, Wang, Tian, Yuan, Krishna, Fox, Mandlekar, and Guo]{duan2024aha}
Jiafei Duan, Wilbert Pumacay, Nishanth Kumar, Yi~Ru Wang, Shulin Tian, Wentao Yuan, Ranjay Krishna, Dieter Fox, Ajay Mandlekar, and Yijie Guo.
\newblock {AHA}: A vision-language-model for detecting and reasoning over failures in robotic manipulation.
\newblock \emph{arXiv preprint arXiv:2410.00371}, 2024.

\bibitem[Sridhar et~al.(2025)Sridhar, Pan, Sharma, and Finn]{sridhar2025memer}
Ajay Sridhar, Jennifer Pan, Satvik Sharma, and Chelsea Finn.
\newblock {MemER}: Scaling up memory for robot control via experience retrieval.
\newblock \emph{arXiv preprint arXiv:2510.20328}, 2025.

\bibitem[Fan et~al.(2025)Fan, Ma, Su, Guo, Wu, Chen, and Li]{fan2025embodiedvideoagent}
Yue Fan, Xiaojian Ma, Rongpeng Su, Jun Guo, Rujie Wu, Xi Chen, and Qing Li.
\newblock {Embodied VideoAgent}: Persistent memory from egocentric videos and embodied sensors enables dynamic scene understanding.
\newblock In \emph{Proceedings of the IEEE/CVF International Conference on Computer Vision (ICCV)}, pages 6342--6352, 2025.

\bibitem[{Qwen Team}(2026{\natexlab{b}})]{qwen38omni}
{Qwen Team}.
\newblock {Qwen3.8-Omni-Flash: Omni Senses. Agentic Delivery.}
\newblock \url{https://qwen.ai/blog?id=qwen3.8-omni-flash}, 2026{\natexlab{b}}.
\newblock Model used: qwen3.8-omni-flash-realtime. Accessed: 2026-12-22.

\bibitem[{NVIDIA}(2026)]{nvidia2026gr00tn17}
{NVIDIA}.
\newblock {Isaac GR00T N1.7}: A foundation model for generalist robots.
\newblock \url{https://github.com/NVIDIA/Isaac-GR00T}, 2026.

\bibitem[Fang et~al.(2026)Fang, Duan, Clay, Wang, Liu, Huang, Fan, Tsai, Chen, Wang, Xing, Cho, Park, Eftekhar, Sushko, Farley, Wadhwa, Harrison, Han, Lee, VanderBilt, Hendrix, Ellawela, Ngoo, Chai, Ren, Farhadi, Fox, and Krishna]{fang2026molmoact2}
Haoquan Fang, Jiafei Duan, Donovan Clay, Sam Wang, Shuo Liu, Weikai Huang, Xiang Fan, Wei-Chuan Tsai, Shirui Chen, Yi~Ru Wang, Shanli Xing, Jaemin Cho, Jae~Sung Park, Ainaz Eftekhar, Peter Sushko, Karen Farley, Angad Wadhwa, Cole Harrison, Winson Han, Ying-Chun Lee, Eli VanderBilt, Rose Hendrix, Suveen Ellawela, Lucas Ngoo, Joyce Chai, Zhongzheng Ren, Ali Farhadi, Dieter Fox, and Ranjay Krishna.
\newblock {MolmoAct2}: Action reasoning models for real-world deployment.
\newblock \emph{arXiv preprint arXiv:2605.02881}, 2026.

\bibitem[Radford et~al.(2023)Radford, Kim, Xu, Brockman, McLeavey, and Sutskever]{radford2023whisper}
Alec Radford, Jong~Wook Kim, Tao Xu, Greg Brockman, Christine McLeavey, and Ilya Sutskever.
\newblock Robust speech recognition via large-scale weak supervision.
\newblock In \emph{Proceedings of the 40th International Conference on Machine Learning}, pages 28492--28518. PMLR, 2023.

\bibitem[{Qwen Team}(2026{\natexlab{a}})]{qwen38}
{Qwen Team}.
\newblock {Qwen3.8-Max}: A new bar for coding and cowork.
\newblock \url{https://qwen.ai/blog?id=qwen3.8}, 2026{\natexlab{a}}.

\end{thebibliography}
}

\end{document}